%% file: main.tex
\documentclass[10pt,twocolumn,letterpaper]{article}

\usepackage{cvpr}              
\usepackage{multirow}

\input{preamble}
\definecolor{cvprblue}{rgb}{0.21,0.49,0.74}
\usepackage[pagebackref,breaklinks,colorlinks,allcolors=cvprblue]{hyperref}

\def\confName{CVPR}
\def\confYear{2027}

\title{Beyond-the-Window: Learning State Memory for Long-Horizon \\ Streaming and Interactive Video Generation
}

\author{
Hongze Chen$^{1,*}$\quad Lunjie Zhu$^{1,*}$\quad Xingtong Ge$^{1}$\quad Runze Zhang$^{2,\dagger}$\quad Weikai Chen$^{2}$\\
Keyang Luo$^{2}$\quad Yingda Yin$^{2}$\quad Xin Wang$^{2}$\quad Jun Zhang$^{1,\dagger}$\\[0.5em]
$^{1}$The Hong Kong University of Science and Technology\\
$^{2}$LIGHTSPEED\\[0.3em]
{\small $^{*}$Equal contribution.\quad $^{\dagger}$Corresponding authors.}
}

\makeatletter
\let\original@startsection\@startsection
\renewcommand{\@startsection}[6]{%
  \def\heading@beforeskip{#4}%
  \def\heading@afterskip{#5}%
  \ifnum#2=1\relax 
    \def\heading@beforeskip{\glueexpr#4*2/3\relax}%
    \def\heading@afterskip{\glueexpr#5*2/3\relax}%
  \fi
  \ifnum#2=2\relax 
    \def\heading@beforeskip{\glueexpr#4*2/3\relax}%
    \def\heading@afterskip{\glueexpr#5*2/3\relax}%
  \fi
  \ifnum#2=4\relax 
    \def\heading@beforeskip{0pt}%
  \fi
  \original@startsection{#1}{#2}{#3}%
    {\heading@beforeskip}{\heading@afterskip}{#6}}
\makeatother

\newcommand{\method}{BeST}

\begin{document}
\setlength{\abovedisplayskip}{0.25 em}
\setlength{\belowdisplayskip}{0.25 em}
\maketitle
\input{figures/teaser}
\input{sec/0_abstract}    
\input{sec/1_intro}
\input{sec/2_related}
\input{sec/3_method}
\input{sec/4_experiments}
\input{sec/5_conclusion}

\section*{LLM Usage Statement}
We used GPT-6 Astra to help identify relevant references and refine author-prepared manuscript text, related-work discussions, and visual materials. GPT-6 Astra also assisted with implementing and improving model, training, and experimental code. We provided the full manuscript to GPT-6.1 Sol to obtain reviewer-style feedback.

The research ideas, hypotheses, scientific claims, and experimental design were developed independently by the authors, without assistance from LLMs or other generative AI tools. The authors take full responsibility for the accuracy and integrity of the manuscript, code, experimental results, and conclusions.
{
    \small
    \bibliographystyle{ieeenat_fullname}
    \bibliography{main}
}

\input{sec/X_suppl}

\end{document}

%% file: preamble.tex
\usepackage{cuted} 

\usepackage{currfile} 

\usepackage{caption} 

%% file: figures/teaser.tex
\begin{strip}
\centering
\includegraphics[width=.99\linewidth]{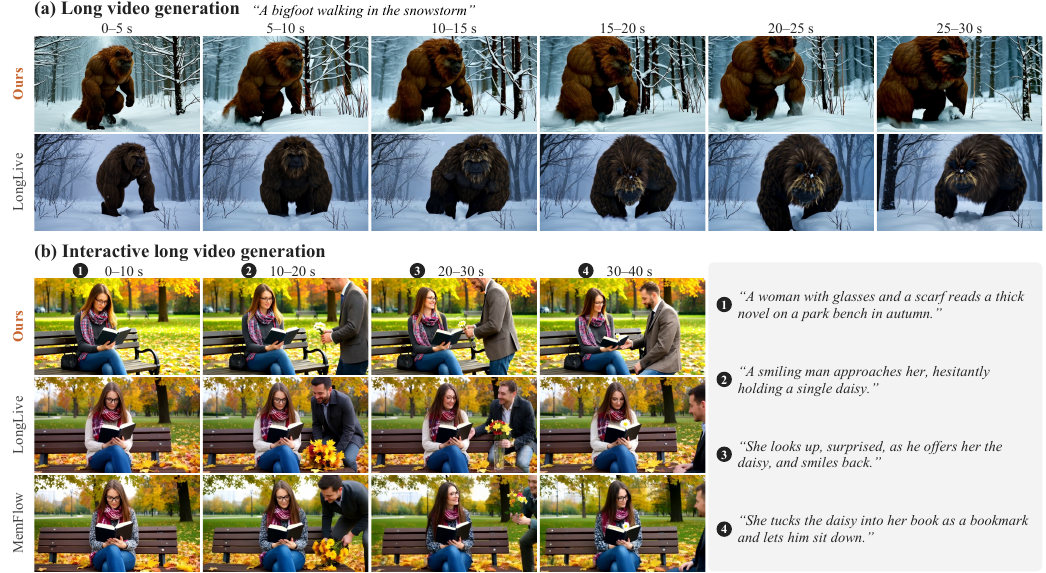}
\captionsetup{hypcap=false}
\vspace{-5pt}
\captionof{figure}{We present \textbf{BeST}, which complements a bounded local KV cache with a recurrent state memory for long-horizon streaming video generation. It maintains consistent appearance and motion over long single-prompt videos~(a), and follows newly introduced prompts while preserving subjects and scenes across segments~(b). In contrast, prior methods largely rely on a limited KV window and lose access to content outside it, so they often fail to realize newly specified interactions and degrade as the video grows longer.}
\captionsetup{hypcap=true}
\label{fig:\currfilebase}
\vspace{-5pt}
\end{strip}

%% file: sec/0_abstract.tex
\begin{abstract}
Long-horizon video generation requires remembering more than the recent past.
Autoregressive (AR) generators typically rely on bounded KV caches that discard older information, limiting visual consistency as generation continues.
We present \method{} (Beyond-the-Window State Memory), which complements local attention with a compact recurrent memory that preserves historical context beyond the attention window.
\method{} continuously updates this memory through joint associative learning with learnable proximity regularization, balancing new evidence against stored information without explicit decay.
To effectively exploit the memory over extended generation, we first adapt it to a pretrained generator, then jointly optimize the generator and memory using distribution matching distillation (DMD). 
Our proposed mixed long-horizon training combines real-video-prefix continuations with self-generated streaming rollouts to mitigate distribution drift.
Experiments on short-video, long-video, and interactive generation demonstrate improved visual quality and consistency while maintaining bounded memory cost. Project page: \url{https://stopaimme.github.io/Beyond-the-Window/}.

\end{abstract}

%% file: sec/1_intro.tex
\section{Introduction}
\label{sec:intro}

Autoregressive (AR) video generation naturally supports streaming and interactive applications~\cite{causvid,huang2026self,zhu2026causal,zhu2026omniliveavatar}, allowing new instructions to be introduced as a video unfolds.
However, maintaining consistency across these interactions is challenging, as previously established subjects and scenes may change over time and reappear much later.
Existing methods~\cite{yang2025longlive, liu2026rollingforcing} typically use bounded KV caches and initial frame anchors, which provide efficient access to recent observations but cannot retain all intermediate changes.
Consequently, the challenge is not merely extending temporal context, but \textbf{maintaining an up-to-date representation of the generated history}.

Recently, recurrent state memory~\cite{yang2025gated,li2026attend,zhu2026sana,vda} has emerged as a promising approach to this problem, enabling historical information to be summarized within bounded storage.
Nevertheless, {a persistent state is not necessarily a reliable or usable memory}.
Repeated updates may interfere with earlier associations, while a pretrained generator may struggle to exploit compressed history under extended self-generated rollouts.
These limitations are particularly relevant to interactive generation, where each new prompt introduces content that must be reconciled with previously established scenes.
Addressing them requires considering \textit{memory maintenance and long-horizon training together}, rather than treating recurrent memory as an isolated architectural component.

Towards this end, we introduce \textit{\method{}}, a framework that extends chunk-wise autoregressive video generation beyond the local attention window through recurrent state memory.
\method{} \textit{complements a bounded KV cache with a compact recurrent state}: the former preserves recent visual details, while the latter maintains historical associations beyond the retained context.
During each chunk's generation, the model reads from the recurrent state; once completed, the chunk's clean features jointly update the memory through a proximity-regularized associative formulation without explicit state decay.
This provides a continuously updated historical representation with bounded storage and per-chunk update costs.

Making this memory effective over long horizons requires more than introducing a recurrent state into a pretrained generator.
We therefore develop a progressive training strategy that first adapts the memory through attention-output and velocity alignment, then jointly optimizes the generator and memory using distribution matching distillation (DMD)~\cite{dmd}. 
To extend training beyond short sequences, our \textit{mixed long-horizon DMD combines real-video-prefix continuations with self-generated streaming rollouts}.
The former provides data-grounded historical context, while the latter exposes the model to accumulated generation errors and evolving prompts, encouraging effective memory utilization throughout streaming and interactive generation.

Extensive experiments on short-video, long-horizon, and interactive generation demonstrate that \method{} achieves superior overall quality over the evaluated baselines.
\method{} preserves subject and scene consistency across extended sequences and changing prompts with bounded memory costs.
Our contributions are summarized as follows:
\begin{itemize}
\item We introduce \method{}, a framework that complements bounded local KV attention with recurrent state memory, enabling long-term context preservation through proximity-regularized associative updates.
\item We develop a progressive memory-aware training strategy that combines pretrained-model adaptation with short-sequence and mixed long-horizon DMD to jointly optimize the generator and memory.
\item Extensive experiments on streaming and interactive video generation demonstrate that \method{} achieves the best overall scores among evaluated baselines, with improved dynamics and consistency.
\end{itemize}

%% file: sec/2_related.tex
\section{Related Work}
\label{sec:related_work}

\subsection{Autoregressive Video Generation}

Video diffusion models such as CogVideoX and Wan~\cite{yang2025cogvideox,wan,kong2024hunyuanvideo,hacohen2024ltx,polyak2024moviegen} jointly denoise all tokens of a clip with bidirectional attention, whose cost grows quadratically with the number of tokens. Moreover, they cannot emit frames causally. Extensions to longer videos through noise rescheduling, frequency blending, enlarged or sparse context, or error-recycling fine-tuning~\cite{qiu2024freenoise,lu2024freelong,guo2025lct,cai2025moc,li2025svi} still operate on bidirectional windows. AR video diffusion instead generates frames or chunks sequentially, conditioned on earlier content~\cite{chen2024diffusion,song2025history,deng2025nova,jin2025pyramidal,teng2025magi,chen2025skyreelsv2,gu2025far}, and distillation into few-step causal generators with KV caching~\cite{ge2026salt,ge2026saltpp,lin2026radian} enables real-time streaming~\cite{causvid,huang2026self,zhu2026causal}.

For long video streams, recent methods combine bounded attention windows with initial-frame sinks~\cite{xiao2024efficient} or anchors, training on long rollouts, and cache refreshing at prompt switches~\cite{henschel2025streamingt2v,cui2025selfforcingpp,liu2026rollingforcing,yang2025longlive,yang2026anchor}, while others mitigate long-horizon degradation such as positional overflow and sink collapse without additional training~\cite{yesiltepe2025infinityrope,yi2025deepforcing,cui2026lol}. These designs keep the cost bounded but retain only part of the generated history, which we complement with a compact recurrent memory.

\subsection{Memory Mechanisms for Video Generation}

Methods that preserve information beyond the local window differ in how history is represented. Retrieval-based methods select earlier frames or tokens relevant to the current prompt or view~\cite{ji2025memflow,yu2025contextasmemory,xiao2026worldmem,chen2026contextforcing,zhao2026relaxforcing,chen2026groundedforcing,mao2026packforcing}. Compression-based methods represent history with fewer tokens~\cite{zhang2026framepack,gu2025far,jiang2026lovic,zhang2025tinyhistory,zhu2025memorize}. State-based methods maintain a persistent representation that is updated during generation, using test-time-training layers, state-space models, or memory tokens and queries~\cite{dalal2025one,po2025long,kim2026memrope,bian2026echo,yu2025videossm}.

Linear attention summarizes key--value history in fixed-size matrices, and gated delta-rule updates turn this summary into a learnable recurrent state~\cite{yang2025gated}. In video diffusion, it has mainly been used to reduce the cost of long spatiotemporal sequences, either in models built with linear blocks or by converting pretrained transformers~\cite{wang2025lingen,chen2025sanavideo,ghafoorian2025attentionsurgery,huang2026linvideo,fang2026salad}. More recent work uses the recurrent state as memory alongside softmax attention~\cite{li2026attend,zhu2026sana,vda}. ARL$^2$~\cite{li2026attend} replaces the growing cross-frame KV cache in its hybrid layers with state memory based on Gated Delta Networks~\cite{yang2025gated}, emphasizing efficiency while maintaining comparable generation quality. All tokens of a frame read the same state, but token-sequential writes do not match this frame-level granularity. We instead retain a bounded KV cache for recent visual details and use state memory to supply long-term context. Building on the joint update rule of Video Delta Attention~\cite{vda}, we align memory reads and writes with chunk-level generation and develop a training strategy for effective memory use over long self-generated sequences.

%% file: sec/3_method.tex
\section{Method}

\subsection{Preliminaries}
\label{sec:preliminaries}

\paragraph{Autoregressive generation and KV caching.}
An AR video model generates latent chunks $X_{1:N}$ sequentially, denoising each chunk $X_n$ conditioned on earlier content and a text prompt $c_n$~\cite{huang2026self,zhu2026causal}. At diffusion time $t$, its query features $Q_n^t$ attend to cached historical keys and values together with those of the current chunk:
\begin{equation}
    O_n^t = \operatorname{softmax}\!\left(
    \frac{Q_n^t (K_{\mathrm{ctx},n}^t)^\top}{\sqrt{d_k}}
    \right)V_{\mathrm{ctx},n}^t,
    \label{eq:cached_attention}
\end{equation}
where $K_{\mathrm{ctx},n}^t$ and $V_{\mathrm{ctx},n}^t$ concatenate the cached keys and values of earlier chunks with those of the current chunk, $d_k$ is the key dimension, and layer and head indices are omitted. Attention is bidirectional within a chunk and causal across chunks. A full-history cache grows with video length, whereas a bounded cache retains only initial sink features and recent context~\cite{yang2025longlive,liu2026rollingforcing}.

\paragraph{Distribution matching distillation.}
DMD~\cite{dmd} trains a few-step generator to align its output distribution $p_{\mathrm{fake}}$ with the data distribution $p_{\mathrm{real}}$ represented by a pretrained diffusion model. Let $p_{\mathrm{fake},t}$ and $p_{\mathrm{real},t}$ denote their respective distributions after forward diffusion at time $t$. The reverse KL objective provides a generator update based on the difference between their scores:
\begin{equation}
    \begin{aligned}
        \nabla_\theta\mathcal{L}_{\mathrm{DMD}}
        &\triangleq \mathbb{E}_{t}\!\left[
        \nabla_\theta D_{\mathrm{KL}}\!\left(
        p_{\mathrm{fake},t}\,\|\,p_{\mathrm{real},t}\right)\right]\\
        &\approx -\mathbb{E}_{t,\epsilon}\!\left[
        \bigl(s_{\mathrm{real}}(X_t,t)
        -s_{\mathrm{fake}}(X_t,t)\bigr)
        \frac{\mathrm{d}G_\theta(\epsilon)}{\mathrm{d}\theta}\right],
    \end{aligned}
    \label{eq:dmd_gradient}
\end{equation}
where $G_\theta$ is the generator, $\epsilon\sim\mathcal{N}(0,I)$ is its input noise, and $X_t=\Psi(G_\theta(\epsilon),t)$ is its output perturbed by forward diffusion $\Psi$. Text conditioning is omitted for brevity. A frozen pretrained model estimates the score $s_{\mathrm{real}}$ of $p_{\mathrm{real},t}$, while a trainable model fitted to generated samples estimates the score $s_{\mathrm{fake}}$ of $p_{\mathrm{fake},t}$. Their difference guides the generator toward the target distribution without requiring a paired ground-truth target for each generated sample.

\begin{figure*}[t]
    \centering
    \includegraphics[width=\linewidth]{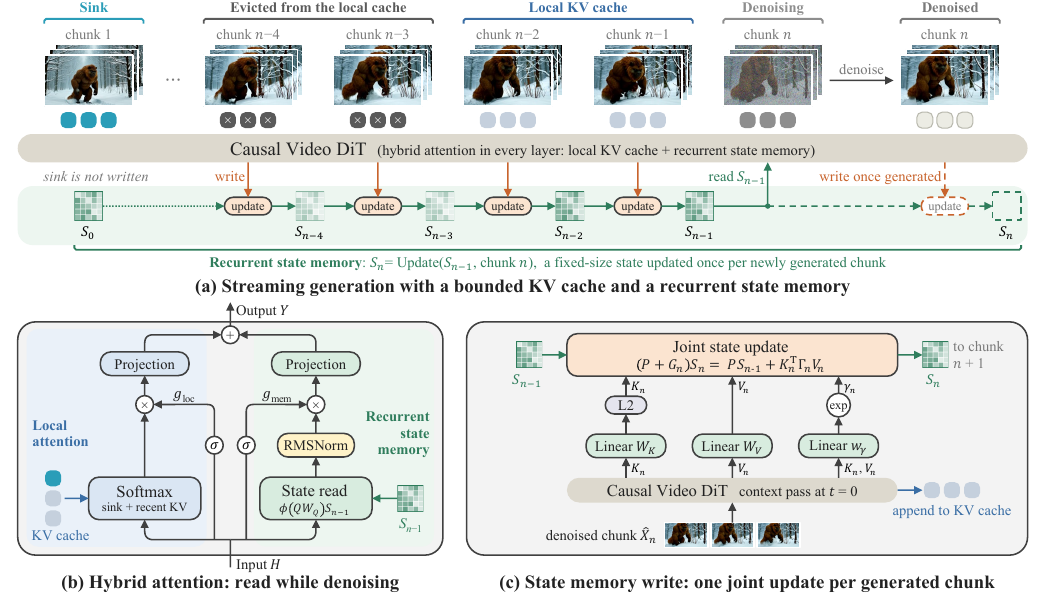}
    \vspace{-20pt}
    \caption{\textbf{Overview.} (a) A causal video DiT generates chunks sequentially. Its attention layers combine a bounded local KV cache, consisting of the initial sink and a recent window, with a recurrent state memory. Each completed non-sink chunk is written into the state once, while chunk $n$ reads $S_{n-1}$ throughout its denoising and is written into the state only after it is fully generated. (b) In every layer, softmax attention over the local cache and the state readout are independently gated and projected before being summed (Eq.~\eqref{eq:memory_fusion}). (c) A context pass over the denoised chunk at $t=0$ refreshes the local cache and yields the features for the joint state update in Eq.~\eqref{eq:memory_write_system}.}
    \label{fig:overview}
    \vspace{-15pt}
\end{figure*}

\subsection{Recurrent State Memory for Chunk-Level Generation}
\label{sec:state_memory}

To retain information beyond the bounded local cache, we augment local attention with a recurrent associative memory that carries historical information across generated chunks. Each layer and attention head maintains a state $S_n\in\mathbb{R}^{d_k\times d_v}$, which maps key features to value features rather than storing individual historical tokens. Chunk $n$ reads the state $S_{n-1}$ built from completed chunks and is written into the state only after its generation is complete (Fig.~\ref{fig:overview}a). We use row-vector features, omit layer and head indices unless needed, and distinguish the chunk index $n$ from diffusion time $t$.

\paragraph{Joint memory writing.}
Video Delta Attention (VDA)~\cite{vda} updates a state by jointly fitting the key--value associations of a frame under a proximity constraint to the previous state. We apply this principle to completed AR chunks, using a learned proximity metric and unbounded positive write strengths, without a decay gate. After chunk $n$ is generated, we pass its clean latent $\widehat X_n$ through the backbone once more at $t=0$, as is standard for refreshing the KV cache. This context pass yields backbone features $\overline K_n,\overline V_n$, with keys taken after QK normalization but before rotary position encoding. Learned per-head projections then give the memory features $K_n=\phi(\overline K_n W_K)$ and $V_n=\overline V_n W_V$, where $\phi$ is row-wise $\ell_2$ normalization. With $M$ denoting the number of latent tokens in a chunk, the new state is
\begin{equation}
    \begin{aligned}
        S_n=\underset{S}{\arg\min}\;&
        \frac{1}{2}\left\|P^{1/2}(S-S_{n-1})\right\|_F^2\\
        &+\frac{1}{2}\sum_{i=1}^{M}\gamma_{n,i}
        \left\|k_{n,i}S-v_{n,i}\right\|_2^2,
    \end{aligned}
    \label{eq:memory_write_objective}
\end{equation}
where $k_{n,i}$ and $v_{n,i}$ are rows of $K_n\in\mathbb{R}^{M\times d_k}$ and $V_n\in\mathbb{R}^{M\times d_v}$. The first term penalizes changes to existing associations; the second fits all new associations with the same state. The positive diagonal matrix $P$, learned per head, initialized to the identity, and shared across chunks, sets the cost of modifying old associations along each key channel. Setting $P=I$ recovers VDA's proximity term without decay.

The write strengths $\gamma_{n,i}>0$ are computed from the backbone KV features as
\begin{equation}
    \begin{aligned}
        r_{n,i}&=[\overline k_{n,i};\overline v_{n,i}]w_\gamma+b_\gamma,\\
        \gamma_{n,i}&=\kappa_\ell\,
        \exp\!\left(\operatorname{clip}(r_{n,i},-r_{\max},r_{\max})\right),
    \end{aligned}
    \label{eq:memory_write_strength}
\end{equation}
where $w_\gamma,b_\gamma$ are learned per head, $\kappa_\ell>0$ is a learned scalar shared by the heads of layer $\ell$, and $r_{\max}$ bounds the logits for numerical safety. Unlike sigmoid write gates, these strengths are not bounded by one and are not normalized across tokens. The diagonal of $P$ and $\kappa_\ell$ are kept positive by softplus parameterizations, so that $P$ and $\kappa_\ell$ respectively control how strongly old associations are protected and how strongly new evidence is written.

Let $\Gamma_n=\operatorname{Diag}(\gamma_{n,1},\ldots,\gamma_{n,M})$ and $G_n=K_n^\top\Gamma_n K_n$. The stationary condition of Eq.~\eqref{eq:memory_write_objective} gives
\begin{equation}
    (P+G_n)S_n=P S_{n-1}+K_n^\top\Gamma_n V_n.
    \label{eq:memory_write_system}
\end{equation}
Equivalently, with the old state's value-prediction residual $E_n=V_n-K_n S_{n-1}$, we have
\begin{equation}
    S_n=S_{n-1}+(P+G_n)^{-1}K_n^\top\Gamma_n E_n.
    \label{eq:memory_residual_update}
\end{equation}
Writing thus revises the associations that the old state fails to explain, and the solve couples correlated writes instead of adding independent token corrections. Unlike VDA~\cite{vda}, we omit the explicit decay gate: repeated multiplicative decay can attenuate still-relevant history even when new writes do not address it, risking premature forgetting over long horizons. Instead, the incoming keys and write strengths determine which directions are overwritten and by how much, with $P$ controlling the cost of modifying old associations. The inherited state is attenuated only through the solve: measured in the metric of $P$, its components along the eigenvectors of $P^{-1/2}G_nP^{-1/2}$ are scaled by $1/(1+\lambda)$, where $\lambda$ is the corresponding eigenvalue. Directions strongly covered by the new keys are overwritten, while weakly covered directions are largely preserved; retention is thus governed by the incoming keys, write strengths, and $P$, rather than by a separate decay gate. We solve Eq.~\eqref{eq:memory_write_system} in FP32 by Cholesky factorization without forming the inverse. Fig.~\ref{fig:overview}c summarizes this write path.

\begin{figure*}[ht]
    \centering
    \includegraphics[width=\linewidth]{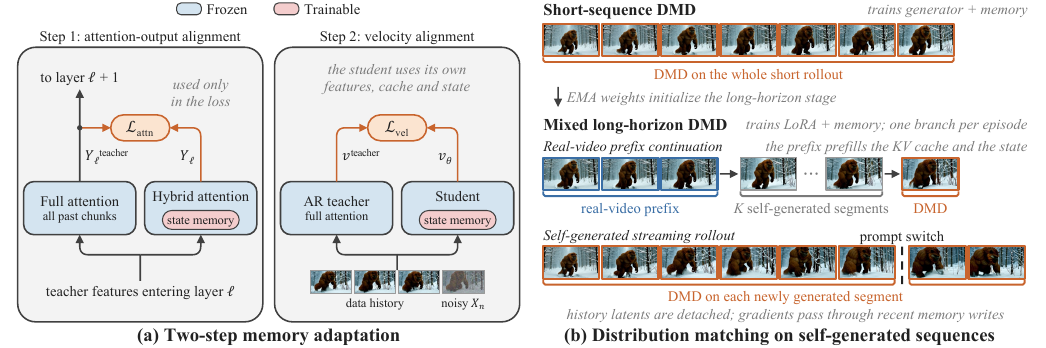}
    \vspace{-20pt}
    \caption{\textbf{Training pipeline.} (a) Memory adaptation with the backbone frozen: Step~1 aligns each layer's attention output with a full-attention teacher on the same input (Eq.~\eqref{eq:adapt_attention}), and Step~2 aligns the final velocity while the student runs on its own features, cache, and state (Eq.~\eqref{eq:adapt_velocity}). (b) Short-sequence DMD trains the generator and memory on short rollouts. Mixed long-horizon DMD samples, for each episode, a real-video-prefix continuation or a streaming rollout with a prompt switch, applying DMD only to newly generated segments.}
    \label{fig:training}
    \vspace{-15pt}
\end{figure*}

\paragraph{Chunk-wise reading and fusion.}
At every diffusion time $t$, queries of the current chunk retrieve values from the same historical state $S_{n-1}$, which remains fixed throughout the denoising of chunk $n$:
\begin{equation}
    R_n^t=\phi(Q_n^t W_Q)\,S_{n-1},
    \label{eq:memory_read}
\end{equation}
where $W_Q$ is learned per head and $Q_n^t$ is taken at the same point as the keys. Following the branch calibration of VDN~\cite{vda}, we normalize the memory readout and gate both branches before separate output projections (Fig.~\ref{fig:overview}b):
\begin{equation}
    \begin{aligned}
        Y_n^t={}&\mathcal{P}_{\mathrm{loc}}\!\left(
        g_{\mathrm{loc}}(H_n^t)\odot O_n^t\right)\\
        &+\mathcal{P}_{\mathrm{mem}}\!\left(
        g_{\mathrm{mem}}(H_n^t)\odot\operatorname{RMSNorm}(R_n^t)\right).
    \end{aligned}
    \label{eq:memory_fusion}
\end{equation}
Here, $O_n^t$ is the local attention output in Eq.~\eqref{eq:cached_attention}, $H_n^t$ is the attention-input hidden representation, and RMSNorm has a learned gain for each head and value channel. The sigmoid gate $g_{\mathrm{loc}}$ outputs one scalar per token and head, while $g_{\mathrm{mem}}$ gates individual channels; the two gates are independent rather than constrained to sum to one. Each $\mathcal{P}$ concatenates heads and projects its branch to the backbone hidden dimension.


\subsection{Training Pipeline}
\label{sec:training}

Training proceeds in two phases (Fig.~\ref{fig:training}). Memory adaptation first fits the newly added memory to the pretrained AR model. Distribution matching training then optimizes the generator together with its memory on self-generated sequences of increasing length.

\paragraph{Two-step memory adaptation.}
Following staged alignment approaches~\cite{li2026attend,vda}, a frozen chunk-wise AR teacher with full-past causal attention~\cite{zhu2026causal} supervises a student that shares its backbone but replaces the full history with local attention and state memory. Only the memory parameters, including its projections and gates, are optimized, and the losses are averaged over training videos, target chunks, and diffusion times.

In the first step, each student attention layer is evaluated on the teacher's hidden features. Let $Y_\ell^{\mathrm{teacher}}$ be the teacher's attention output at layer $\ell$ after output projection, and $Y_\ell$ the student's output in Eq.~\eqref{eq:memory_fusion} on the same input. We minimize the layer-wise relative error
\begin{equation}
    \mathcal{L}_{\mathrm{attn}}
    =\sum_{\ell}
    \frac{\|Y_\ell-Y_\ell^{\mathrm{teacher}}\|_F^2}
    {\max\!\left(\|Y_\ell^{\mathrm{teacher}}\|_F^2,\delta\right)},
    \label{eq:adapt_attention}
\end{equation}
where $\delta>0$ prevents division by zero. Teacher outputs propagate to subsequent layers, so each memory-augmented layer learns from pretrained features before the new branches interact.

The second step, initialized from the first step, runs the student on its own hidden features, cache, and state. For a noisy target chunk $X_n^t$ with text condition $c_n$, we match the final velocity predictions of the student $v_\theta$ and the teacher $v^{\mathrm{teacher}}$:
\begin{equation}
    \mathcal{L}_{\mathrm{vel}}
    =\left\|v_\theta(X_n^t,t,c_n)-v^{\mathrm{teacher}}(X_n^t,t,c_n)\right\|_2^2.
    \label{eq:adapt_velocity}
\end{equation}
This trains the memory under the student's own feature distribution and accounts for interactions across layers.

\paragraph{Short-sequence DMD.}
After adaptation, we jointly optimize the generator backbone and memory on short AR rollouts using the DMD gradient in Eq.~\eqref{eq:dmd_gradient}. Unlike adaptation, the historical context now comes from the generator's own predictions. Generator updates alternate with training the fake-score model on generated samples, while the pretrained real-score model remains frozen. This phase moves from matching individual teacher outputs to optimizing the generated distribution, and its EMA weights initialize the subsequent long-horizon training.

\paragraph{Mixed long-horizon DMD.}
Short rollouts expose the memory to only a limited range of histories, whereas training exclusively on long self-generated sequences repeatedly exposes the model to accumulated errors and distribution drift. We therefore mix two forms of training context. For a \emph{real-video-prefix continuation}, we causally prefill the local cache and state from a data prefix, generate a sampled number of continuation segments, and apply DMD to the final generated segment. The prefix supplies data-grounded historical context; the continuation is not supervised by a paired real future. For a \emph{self-generated streaming rollout}, we follow LongLive's streaming long tuning~\cite{yang2025longlive}: the generator first produces a short segment from scratch and then repeatedly extends its own rollout, conditioning each new segment on the stored local cache and memory state, until a preset maximum length is reached. DMD is applied only to each newly generated segment, so the short-horizon teacher supervises content within its competence while the successive updates cover the entire rollout. Each rollout contains one prompt switch at a sampled position. Following LongLive~\cite{yang2025longlive}, we recache KV features under the new prompt and use them to rebuild the memory state and local KV cache.

At each episode boundary, we sample either a prefix continuation or a complete streaming rollout. As in LongLive, previously generated latents and cached backbone features are detached and act as a fixed causal context. In addition, gradients are retained through a bounded sequence of recent memory writes, so that the memory parameters receive a learning signal from their effect on subsequent generation. In this phase, we train LoRA adapters on the generator and fake-score model together with the memory parameters.

%% file: sec/4_experiments.tex
\section{Experiments}
\label{sec:experiments}
\subsection{Implementation}
\label{sec:exp_setup}

We build \method{} on the chunk-wise Causal Forcing model~\cite{zhu2026causal}, a four-step AR generator distilled from Wan2.1-T2V-1.3B~\cite{wan} that produces three latent frames per chunk at $832\times480$ resolution. Local attention keeps the first chunk as a sink together with a nine-frame recent window, and each layer maintains a $128\times128$ state per attention head. We first adapt the memory to the frozen backbone on the Wan2.1-14B-synthesized dataset released with rCM~\cite{zheng2026rcm}. We then apply short-sequence DMD on VidProM~\cite{wang2024vidprom} prompts, followed by mixed long-horizon DMD with LoRA. In the mixed stage, real-video prefixes are drawn from MiraData~\cite{ju2024miradata}, and self-generated rollouts follow LongLive's streaming long tuning~\cite{yang2025longlive}, using its prompts for 60\,s sequences with one prompt switch.

\begin{table}[t]
\centering
\small
\setlength{\tabcolsep}{2pt}
\renewcommand{\arraystretch}{0.75}
\caption{\textbf{Single-prompt 5\,s generation evaluation} on the official VBench prompt suite. }
\vspace{-8pt}
\label{tab:exp_short}
\begin{tabular*}{\linewidth}{@{\extracolsep{\fill}}lcccc@{}}
\toprule
Model & \shortstack{Throughput\\(FPS) $\uparrow$} & Total $\uparrow$ & Quality $\uparrow$ & Semantic $\uparrow$ \\
\midrule
Wan2.1~\cite{wan} & 1.39 & 84.15 & 85.00 & 80.76 \\
LTX-Video~\cite{hacohen2024ltx} & 14.98 & 81.17 & 83.18 & 73.12 \\
\midrule
CausVid~\cite{causvid} & 19.07 & 83.63 & 84.86 & 78.69 \\
Self Forcing~\cite{huang2026self} & \underline{19.12} & 84.52 & 85.39 & 81.04 \\
Causal Forcing~\cite{zhu2026causal} & 19.03 & \underline{85.04} & \underline{86.14} & 80.63 \\
LongLive~\cite{yang2025longlive} & \textbf{20.70} & 83.59 & 84.21 & \underline{81.12} \\
Echo-Infinity~\cite{bian2026echo} & 17.35 & 84.34 & 85.36 & 80.24 \\
\midrule
\textbf{Ours} & 17.63 & \textbf{85.50} & \textbf{86.57} & \textbf{81.22} \\
\bottomrule
\end{tabular*}
\vspace{-15pt}
\end{table}

\subsection{Short-Video Generation}
\label{sec:exp_short}

We first evaluate short-video generation on VBench~\cite{huang2024vbench} using its official prompts, and compare with two bidirectional video diffusion models, Wan2.1-T2V-1.3B~\cite{wan} and LTX-Video~\cite{hacohen2024ltx}, as well as open-source AR video generators of the same scale: CausVid~\cite{causvid}, Self Forcing~\cite{huang2026self}, Causal Forcing~\cite{zhu2026causal}, LongLive~\cite{yang2025longlive}, and Echo-Infinity~\cite{bian2026echo}. As shown in Table~\ref{tab:exp_short}, \method{} achieves the highest total, quality, and semantic scores, showing that the state memory does not compromise short-clip generation. Our method is moderately slower than KV-cache-only AR baselines but slightly faster than Echo-Infinity, which also uses state memory. It is also much faster than the bidirectional Wan2.1 and faster than LTX-Video, while achieving higher scores than both, offering improved generation quality with competitive efficiency.

\subsection{Long Video Generation}
\label{sec:exp_long}

We evaluate single-prompt long-video generation on VBench-Long~\cite{huang2025vbench++} using its official prompt set, and compare with Self Forcing~\cite{huang2026self}, Rolling Forcing~\cite{liu2026rollingforcing}, LongLive~\cite{yang2025longlive}, MemFlow~\cite{ji2025memflow}, and Echo-Infinity~\cite{bian2026echo}. For each prompt, we generate five 30\,s videos and split each video into clips using the official VBench-Long scripts.

\begin{table}[t]
\centering
\small
\setlength{\tabcolsep}{3pt}
\renewcommand{\arraystretch}{0.75}
\caption{\textbf{Single-prompt 30\,s generation evaluation} on the official VBench-Long prompt suite.}
\label{tab:exp_long}
\vspace{-8pt}
\begin{tabular*}{\linewidth}{@{\extracolsep{\fill}}lrrr@{}}
\toprule
\multirow{2}{*}{Model} & \multicolumn{3}{c}{Evaluation scores $\uparrow$} \\
\cmidrule(lr){2-4}
 & Total & Quality & Semantic \\
\midrule
Self Forcing~\cite{huang2026self} & 82.62 & 83.75 & 78.07 \\
Rolling Forcing~\cite{liu2026rollingforcing} & 83.09 & 84.03 & 79.33 \\
LongLive~\cite{yang2025longlive} & 83.33 & 84.04 & \textbf{80.50} \\
MemFlow~\cite{ji2025memflow} & 83.39 & 84.18 & 80.22 \\
Echo-Infinity~\cite{bian2026echo} & \underline{83.93} & \underline{85.10} & 79.24 \\
\midrule
\textbf{Ours} & \textbf{84.47} & \textbf{85.50} & \underline{80.36} \\
\bottomrule
\end{tabular*}
\vspace{-15pt}
\end{table}

\begin{figure*}[h]
    \centering
    \includegraphics[width=\linewidth]{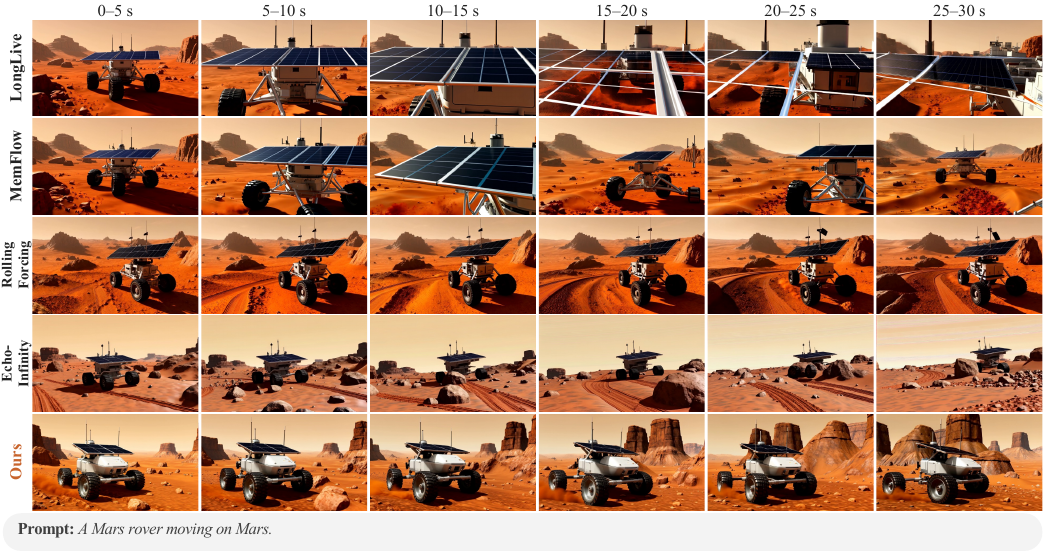}
    \vspace{-20pt}
    \caption{\textbf{Qualitative comparison on single-prompt 30\,s generation.} LongLive and MemFlow exhibit substantial subject drift, while Rolling Forcing produces limited motion. Our method maintains subject consistency while preserving motion over the generated sequence.}
    \vspace{-15pt}
    \label{fig:exp_long}
\end{figure*}

As shown in Table~\ref{tab:exp_long}, \method{} ranks first in total and quality scores and second in semantic score, behind LongLive. These results demonstrate the effectiveness of our approach for long-video generation. Fig.~\ref{fig:exp_long} compares generated frames across the 30\,s sequence. Our method achieves a better balance of subject consistency and motion than the baselines. LongLive and MemFlow~\cite{ji2025memflow} show substantial changes in the rover's appearance and scale; in LongLive, the solar panels eventually dominate the view. Rolling Forcing maintains a consistent rover, but its position and pose change little over time, despite the prompt requesting motion. Echo-Infinity retains the rover's overall identity and exhibits milder drift, although its appearance still changes over the sequence. In contrast, \method{} preserves the rover's appearance while it moves through the scene, illustrating how our state memory supports long-term consistency without sacrificing motion.

\begin{table*}[t]
\centering
\small
\setlength{\tabcolsep}{3pt}
\renewcommand{\arraystretch}{0.7}
\caption{\textbf{Multi-prompt 60\,s interactive generation on the MemFlow benchmark.} Quality is evaluated over the complete video; CLIP is evaluated separately for each prompt segment.}
\label{tab:exp_interactive}
\vspace{-8pt}
\begin{tabular*}{\linewidth}{@{\extracolsep{\fill}}lrrrrrrrr@{}}
\toprule
\multirow{2}{*}{Method} & \multirow{2}{*}{\shortstack{Quality\\Score $\uparrow$}} & \multirow{2}{*}{\shortstack{CLIP\\mean $\uparrow$}} & \multicolumn{6}{c}{CLIP Score $\uparrow$} \\
\cmidrule(lr){4-9}
 & & & 0--10s & 10--20s & 20--30s & 30--40s & 40--50s & 50--60s \\
\midrule
LongLive~\cite{yang2025longlive} & \underline{85.72} & \underline{32.00} & 34.08 & \underline{32.04} & \textbf{32.04} & \underline{31.38} & \textbf{31.74} & \underline{30.71} \\
MemFlow~\cite{ji2025memflow} & 85.37 & 31.51 & \underline{34.12} & 31.49 & 31.33 & 30.74 & 31.10 & 30.28 \\
Echo-Infinity~\cite{bian2026echo} & 85.02 & 31.21 & 33.91 & 31.12 & 31.26 & 30.54 & 30.61 & 29.85 \\
\midrule
\textbf{Ours} & \textbf{86.44} & \textbf{32.05} & \textbf{34.26} & \textbf{32.15} & \underline{31.83} & \textbf{31.64} & \underline{31.45} & \textbf{30.98} \\
\bottomrule
\end{tabular*}
\vspace{-10pt}
\end{table*}

\subsection{Interactive Video Generation}
\label{sec:exp_interactive}

\begin{figure*}[h]
    \centering
    \includegraphics[width=\linewidth]{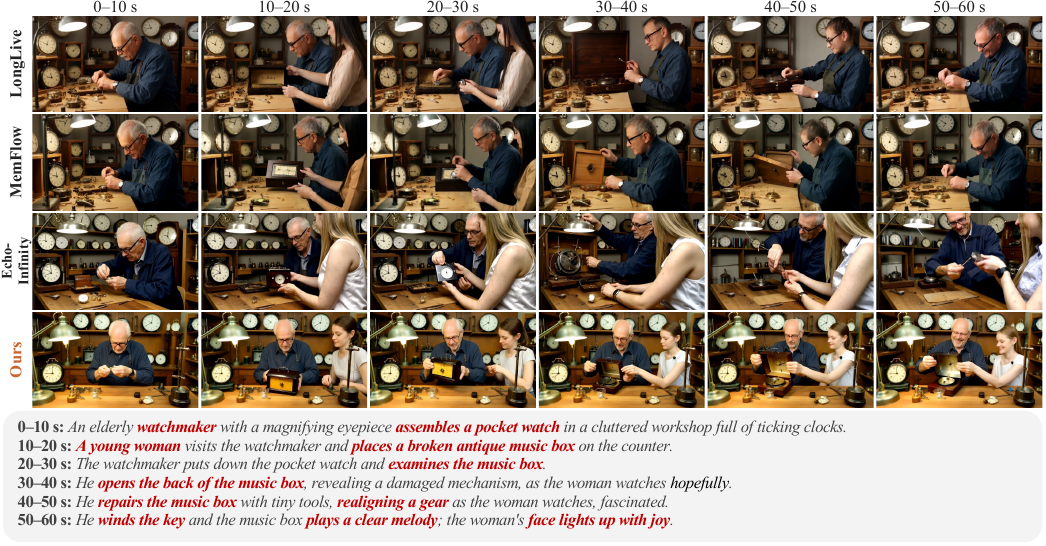}
    \vspace{-20.5pt}
    \caption{\textbf{Qualitative comparison on 60\,s interactive generation.} Each column shows one frame from a 10\,s prompt segment, and red text marks newly introduced content. \method{} follows prompt changes while maintaining character and scene consistency.}
    \label{fig:exp_interactive}
    \vspace{-12pt}
\end{figure*}

\begin{figure*}[h]
    \centering
    \includegraphics[width=\linewidth]{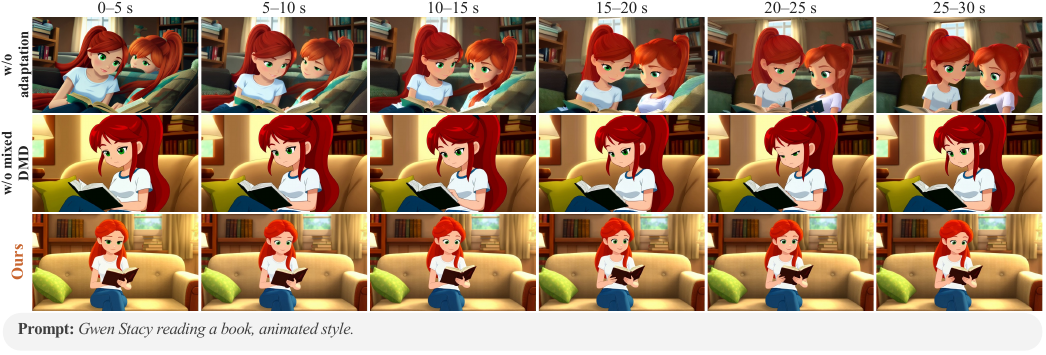}
    \vspace{-20.5pt}
    \caption{\textbf{Qualitative ablation of the training strategy on 30\,s generation.} Memory adaptation limits distribution shift after introducing state memory, while mixed long-horizon DMD helps preserve visual quality.}
    \label{fig:exp_ablation}
    \vspace{-15pt}
\end{figure*}

For a fair comparison, we follow the interactive benchmark introduced by MemFlow~\cite{ji2025memflow}, which contains 100 narrative scripts. Each script consists of six consecutive 10\,s prompts, and we generate five 60\,s videos per script. We compare with LongLive~\cite{yang2025longlive}, MemFlow, and Echo-Infinity~\cite{bian2026echo}. Following LongLive, we assess long-horizon quality over each complete video using the VBench-Long dimensions that support customized prompt videos: subject consistency, background consistency, motion smoothness, aesthetic quality, and imaging quality. To evaluate semantic adherence, we split each video at prompt boundaries and compute a CLIP~\cite{radford2021clip} score for each segment against its corresponding prompt.

As shown in Table~\ref{tab:exp_interactive}, \method{} achieves the highest Quality Score and the best average CLIP score, with the best or second-best CLIP score in every segment. Fig.~\ref{fig:exp_interactive} shows that LongLive and MemFlow exhibit substantial character inconsistency: the watchmaker's appearance changes, and the young woman is no longer visible in later segments. Echo-Infinity, which also uses a state memory, maintains better character consistency, but the workshop's background and details still change over time. In contrast, our model follows the newly introduced instructions while keeping both characters and the scene consistent across prompt switches.

\subsection{Ablation Study}
\label{sec:exp_ablation}
We ablate the two main components of our training strategy while retaining the state-memory architecture. Both variants are evaluated on VBench-Long using the same single-prompt protocol, with five 30\,s videos per prompt. Additional ablations in Appendix compare BeST with a cache-only baseline and a variant using the original VDA update.
\begin{table}[ht]
    \centering
    \small
    \setlength{\tabcolsep}{2pt}
    \renewcommand{\arraystretch}{0.7}
    \caption{\textbf{Ablation of the training strategy on 30\,s generation.} Our training strategy effectively integrates state memory into the pretrained video generator.}
    \label{tab:exp_ablation}
    \vspace{-8pt}
    \begin{tabular*}{\linewidth}{@{\extracolsep{\fill}}lrrrr@{}}
        \toprule
        Variant & Total $\uparrow$ & Quality $\uparrow$ & Semantic $\uparrow$ & \shortstack{Dynamic\\degree $\uparrow$} \\
        \midrule
        w/o adaptation & 81.99 & 83.15 & 77.32 & 44.89 \\
        w/o mixed DMD & 82.85 & 84.27 & 77.20 & 54.48 \\
        \midrule
        Full model & \textbf{84.47} & \textbf{85.50} & \textbf{80.36} & \textbf{58.59} \\
        \bottomrule
    \end{tabular*}
    \vspace{-18pt}
\end{table}

\paragraph{Memory adaptation.} Adaptation aligns the memory-augmented model with the pretrained teacher, limiting the distribution shift introduced by the new memory and stabilizing subsequent DMD training. Skipping this stage lowers all four metrics in Table~\ref{tab:exp_ablation}, with the largest declines among the variants in total score, quality, and dynamic degree. In Fig.~\ref{fig:exp_ablation}, this variant exhibits a noticeably different visual style and introduces an additional character, consistent with a shift in the generated distribution. These observations support aligning the new memory with the pretrained model before joint distribution matching.

\paragraph{Mixed long-horizon DMD.} The \emph{w/o mixed DMD} variant replaces the mixed long-horizon stage with self-generated streaming long tuning only. Training solely on self-generated histories lets rollout errors accumulate and pushes the context away from the real-data distribution. Accordingly, this variant degrades on all metrics and, as shown in Fig.~\ref{fig:exp_ablation}, produces lower visual quality despite preserving the character's identity. These results support incorporating real-video prefixes to provide data-grounded context and mitigate distribution drift during long-horizon training.

%% file: sec/5_conclusion.tex
\section{Conclusion}
\label{sec:conclusion}

We presented \method{}, an autoregressive framework for streaming and interactive video generation integrating recurrent linear-attention state memory into a pretrained generator. Complementing the local KV cache, the memory retains context beyond the attention window to improve long-term consistency and helps the model learn the dynamic evolution of scenes. To make it effective, we develop a training strategy that goes beyond simply introducing a memory module. Memory adaptation aligns the augmented model with the pretrained teacher, providing a stable initialization for subsequent DMD training; short-sequence DMD teaches the generator to use its memory, while mixed long-horizon DMD combines real-video-prefix continuations with self-generated rollouts to mitigate accumulated errors and distribution drift. Experiments on short-video, long-video, and interactive generation demonstrate overall performance gains, with consistent subjects and scenes, sustained motion, and prompt adherence. Future directions include evaluating our approach in camera-controlled interactive world models, training memory to capture the evolution of an implicit world state, and improving state-memory efficiency.

%% file: sec/X_suppl.tex
\clearpage
\setcounter{page}{1}
\maketitlesupplementary
\appendix
\input{sec/supp_experiments}
\input{sec/supp_implementation}

%% file: sec/supp_experiments.tex
\section{Additional Experiments}
\label{supp:experiments}

We provide additional comparisons with ARL$^2$ and ablations of the memory design and training strategy. All experiments follow the evaluation protocols in the main paper: five 30\,s videos per prompt for single-prompt VBench-Long evaluation, and five 60\,s videos per six-prompt script for the MemFlow interactive benchmark. 

\subsection{Comparison with ARL$^2$}
\label{supp:arl2}

ARL$^2$~\cite{li2026attend} replaces the growing KV cache in its hybrid layers with state memory based on Gated Delta Networks~\cite{yang2025gated}, emphasizing efficiency while maintaining comparable generation quality. As discussed in the main paper, all tokens of a frame read the same state, whereas writes are performed sequentially over tokens. This creates a mismatch between token-level memory writing and the frame- or chunk-level granularity of AR video generation. Moreover, replacing the cross-frame KV cache with state memory in these hybrid layers overlooks the cache's role in providing direct access to recent visual information, placing both recent context and long-range history in a compressed recurrent state. Our method instead jointly writes each completed chunk and retains a bounded local KV cache for recent visual information, using state memory to complement it with longer-range context.

\begin{table}[t]
    \centering
    \small
    \setlength{\tabcolsep}{3pt}
    \renewcommand{\arraystretch}{0.75}
    \caption{\textbf{Comparison with ARL$^2$ on single-prompt 30\,s generation.} We use the VBench-Long protocol from the main paper. Best and second-best results are marked in bold and underlined, respectively.}
    \label{tab:supp_arl2_long}
    \vspace{-8pt}
    \begin{tabular*}{\linewidth}{@{\extracolsep{\fill}}lrrr@{}}
        \toprule
        \multirow{2}{*}{Model} & \multicolumn{3}{c}{Evaluation scores $\uparrow$} \\
        \cmidrule(lr){2-4}
         & Total & Quality & Semantic \\
        \midrule
        ARL$^2$-50\%~\cite{li2026attend} & 81.37 & 82.47 & \underline{76.95} \\
        ARL$^2$-75\%~\cite{li2026attend} & \underline{81.56} & \underline{83.46} & 73.95 \\
        \midrule
        \textbf{Ours} & \textbf{84.47} & \textbf{85.50} & \textbf{80.36} \\
        \bottomrule
    \end{tabular*}
    \vspace{-10pt}
\end{table}

\paragraph{Quantitative comparison.}
Table~\ref{tab:supp_arl2_long} shows that \method{} outperforms both released ARL$^2$ variants, with 50\% and 75\% hybrid layers, on all three aggregate scores. The total-score improvements are 3.10 points over ARL$^2$-50\% and 2.91 points over ARL$^2$-75\%. While the 75\% variant obtains higher total and quality scores than the 50\% variant, its semantic score is lower. The consistent gains in total, quality, and semantic scores support our rationale for aligning memory writes with AR generation granularity while preserving direct access to recent visual information through the local KV cache.

\begin{figure*}[p]
    \centering
    \includegraphics[width=\linewidth]{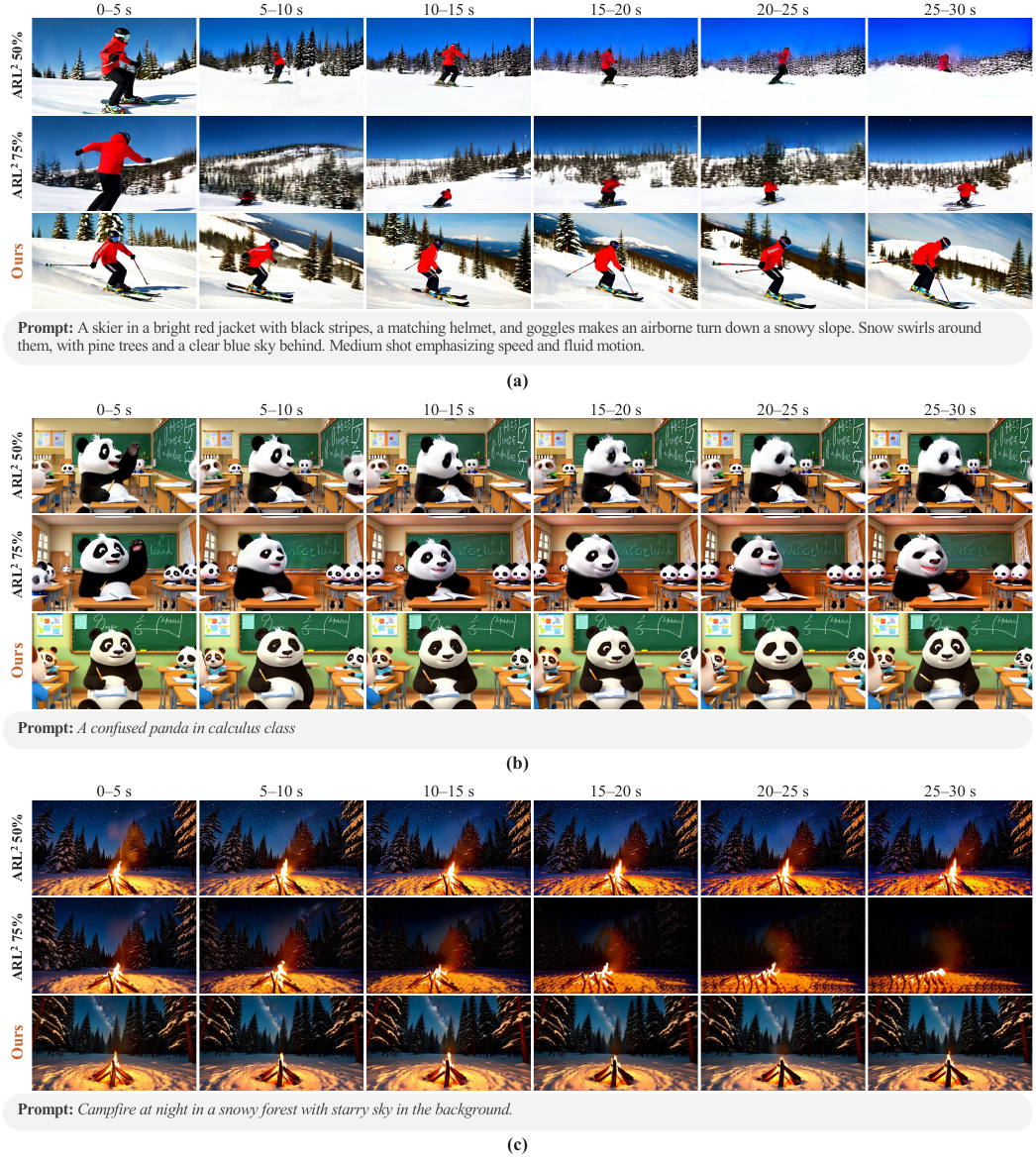}
    \caption{\textbf{Qualitative comparison with ARL$^2$ on 30\,s generation.} Each column samples a successive 5\,s interval. The examples include (a) skiing, (b) a panda in a calculus class, and (c) a campfire in a snowy forest. Both ARL$^2$ variants exhibit temporal drift in subject appearance or scene details, with particularly pronounced scene degradation in later frames. Our method better preserves subject and scene consistency over the sequence.}
    \label{fig:supp_arl2_long}
\end{figure*}

\paragraph{Qualitative comparison.}
Fig.~\ref{fig:supp_arl2_long} illustrates progressive drift in ARL$^2$ across both dynamic and relatively static scenes. In the skiing example, both ARL$^2$ variants progressively lose the skier's initial scale and visible detail, while the composition changes substantially. In the classroom example, the panda's facial appearance and surrounding details change over time. Drift is also visible in the snowy campfire scene: in particular, ARL$^2$-75\% progressively darkens the forest and sky, losing the initial scene structure. In contrast, \method{} better preserves the skier's appearance during motion, the panda's identity, and the campfire scene's layout. Together with the quantitative results, these examples support using chunk-aligned state memory to complement, rather than replace, the local KV cache for consistent long-horizon generation.

\subsection{Ablation Studies}
\label{supp:ablations}

We extend the two training ablations in the main paper with two memory ablations, and evaluate all four variants on both single-prompt and interactive generation. \emph{Identity + decay} fixes the proximity metric to $P=I$ and introduces the decay gate of VDA~\cite{vda}, while retaining chunk-wise joint writes. \emph{w/o memory} removes the state-memory branch during training and inference, retaining only the attention sink and local KV cache. \emph{w/o adaptation} skips both memory-adaptation steps before DMD. \emph{w/o mixed DMD} replaces mixed long-horizon DMD with self-generated streaming long tuning only, rather than removing the long-horizon stage altogether.

\begin{table}[t]
    \centering
    \small
    \setlength{\tabcolsep}{3pt}
    \renewcommand{\arraystretch}{0.8}
    \caption{\textbf{Ablations on single-prompt 30\,s generation.} We report VBench-Long scores using the same protocol as the main paper. Best results are marked in bold.}
    \label{tab:supp_ablation_long}
    \vspace{-8pt}
    \begin{tabular*}{\linewidth}{@{\extracolsep{\fill}}lrrr@{}}
        \toprule
        Variant & Total $\uparrow$ & Quality $\uparrow$ & Semantic $\uparrow$ \\
        \midrule
        Identity + decay & 82.58 & 84.74 & 73.97 \\
        w/o memory & 83.90 & 85.16 & 79.24 \\
        w/o adaptation & 81.99 & 83.15 & 77.32 \\
        w/o mixed DMD & 82.85 & 84.27 & 77.20 \\
        \midrule
        Full model & \textbf{84.47} & \textbf{85.50} & \textbf{80.36} \\
        \bottomrule
    \end{tabular*}
    \vspace{-10pt}
\end{table}

\paragraph{Identity + decay memory.}
This variant follows the identity proximity term and decay parameterization of VDA~\cite{vda}. For each head, a learned, input-dependent key-channel gate $\alpha_n\in(0,1)^{d_k}$ is predicted from the mean attention-input hidden features of the completed chunk. Writing uses the decayed state as its reference:
\begin{equation}
    (I+K_n^\top\Gamma_n K_n)S_n
    =D_n S_{n-1}+K_n^\top\Gamma_n V_n,
    \label{eq:supp_identity_decay}
\end{equation}
where $D_n=\operatorname{Diag}(\alpha_n)$ and the remaining notation follows the main paper. Unlike our update with a learned proximity metric and no explicit decay gate, this gate directly attenuates inherited state channels at every write, including information not directly addressed by the incoming keys. Although the decay gate is input-dependent and channel-wise, its repeated attenuation can weaken still-relevant historical associations even when they are not addressed by the current writes. Our method instead lets the incoming keys, write strengths, and learned proximity metric jointly determine retention, without an explicit decay gate.

As shown in Table~\ref{tab:supp_ablation_long}, this variant obtains 82.58 total and 73.97 semantic scores, compared with 84.47 and 80.36 for the full model. In Fig.~\ref{fig:supp_ablation_long}, the rover's appearance and framing become unstable, the bigfoot leaves much of the view in later frames, and the panda's appearance and kitchen details drift. These results are consistent with weaker long-term retention. 

\paragraph{Removing state memory.}
The \emph{w/o memory} model retains the same three-latent-frame sink and nine-latent-frame recent window, but has no recurrent memory parameters or adaptation stage. It is trained with short-sequence DMD and mixed long-horizon DMD. Its 30\,s results remain competitive in aggregate quality, but fall below the full model on all three scores. Fig.~\ref{fig:supp_ablation_long} shows changes in the rover's geometry and the bigfoot's appearance, illustrating the difficulty of preserving long-range visual information with only a fixed sink and a bounded recent window. Despite these consistency limitations, its total score of 83.90 exceeds LongLive's 83.33 reported in the main paper, even with the same sink and local-window sizes. This is consistent with a benefit from mixed long-horizon training: real-video-prefix continuations provide data-grounded context and help mitigate error accumulation from long self-generated histories.

\paragraph{Skipping memory adaptation.}
The \emph{w/o adaptation} variant retains state memory but omits its alignment with the pretrained teacher before joint DMD training. It has the lowest total and quality scores in Table~\ref{tab:supp_ablation_long}, at 81.99 and 83.15. The additional examples in Fig.~\ref{fig:supp_ablation_long} show changes in visual style and subject depiction, including a different rendering of the rover and a more animal-like appearance of the bigfoot. These observations agree with the analysis in the main paper: introducing an unadapted memory perturbs the pretrained generator's output distribution and gives subsequent DMD a poorer initialization. Memory adaptation helps limit this shift and supports stable optimization and effective use of the new state memory.

\paragraph{Replacing mixed long-horizon DMD.}
Training only on self-generated streaming histories lowers the quality score from 85.50 to 84.27 and the semantic score from 80.36 to 77.20. Fig.~\ref{fig:supp_ablation_long} shows reduced visual quality even where the subject remains recognizable. Motion can also be affected: in the bigfoot example in panel (b), the sampled frames of \emph{w/o mixed DMD} show limited changes in pose despite the walking prompt. The full model better combines subject preservation with visible motion. These observations complement the training ablation in the main paper and support mixing real-video-prefix continuations with self-generated rollouts to reduce long-horizon distribution drift.

\begin{figure*}[p]
    \centering
    \includegraphics[width=\linewidth,trim=0bp 280bp 0bp 0bp,clip]{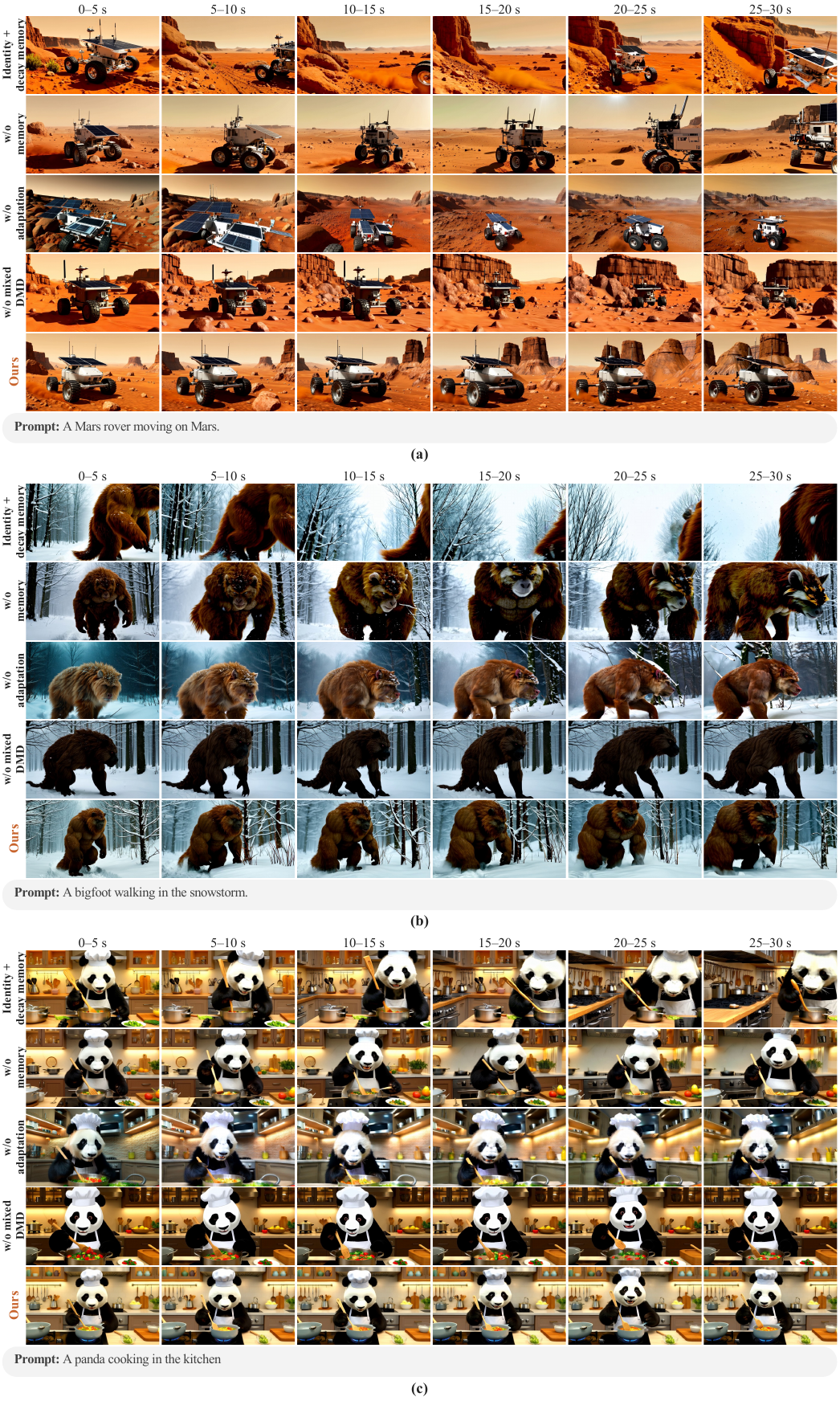}
    \vspace{-5pt}
    \caption{\textbf{Additional qualitative ablations on single-prompt 30\,s generation.} Each column samples a successive 5\,s interval for (a) a Mars rover and (b) a bigfoot walking in a snowstorm; panel (c) continues on the following page. The memory ablations exhibit subject or scene drift; skipping adaptation changes visual style and subject depiction; using only self-generated long tuning reduces quality and, in some examples, visible motion. The full model better balances consistency, visual quality, and motion.}
    \label{fig:supp_ablation_long}
\end{figure*}

\begin{figure*}[p]
    \ContinuedFloat
    \centering
    \includegraphics[width=\linewidth,trim=0bp 0bp 0bp 557bp,clip]{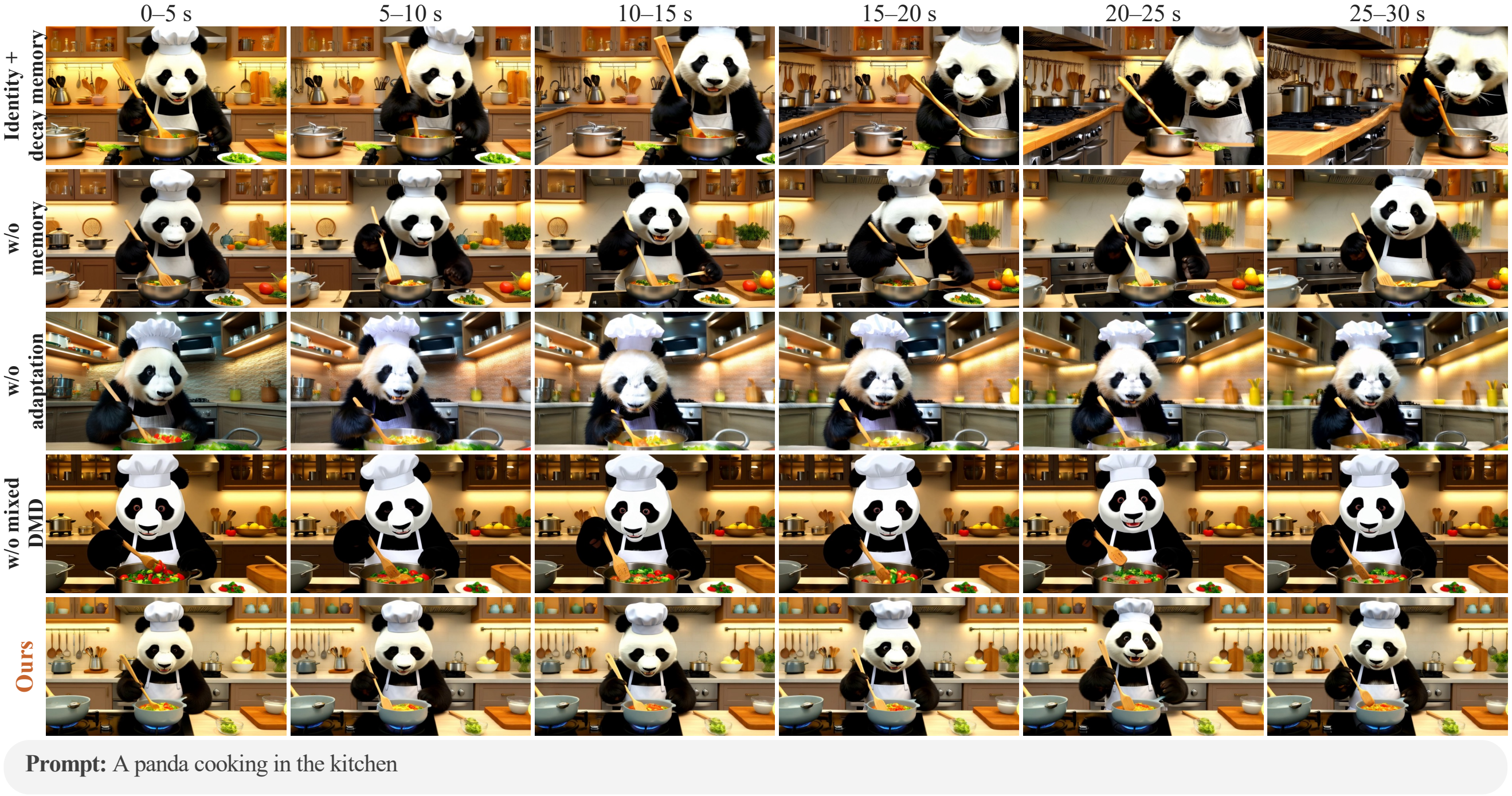}
    \vspace{-5pt}
    \caption[]{\textbf{Additional qualitative ablations on single-prompt 30\,s generation (continued).} Panel (c) shows a panda cooking in a kitchen, with the same row order and temporal intervals as panels (a) and (b).}
    \label{fig:supp_ablation_long_continued}
\end{figure*}

\begin{table*}[t]
    \centering
    \small
    \setlength{\tabcolsep}{3pt}
    \renewcommand{\arraystretch}{0.75}
    \caption{\textbf{Ablations on multi-prompt 60\,s interactive generation on the MemFlow benchmark.} Quality is evaluated over each complete video, while CLIP is evaluated against the corresponding prompt for each nominal 10\,s segment. CLIP mean is the aggregate score before rounding the displayed segment values. Best results are marked in bold.}
    \label{tab:supp_ablation_interactive}
    \vspace{-8pt}
    \begin{tabular*}{\linewidth}{@{\extracolsep{\fill}}lrrrrrrrr@{}}
        \toprule
        \multirow{2}{*}{Variant} & \multirow{2}{*}{\shortstack{Quality\\Score $\uparrow$}} & \multirow{2}{*}{\shortstack{CLIP\\mean $\uparrow$}} & \multicolumn{6}{c}{CLIP Score $\uparrow$} \\
        \cmidrule(lr){4-9}
         & & & 0--10s & 10--20s & 20--30s & 30--40s & 40--50s & 50--60s \\
        \midrule
        Identity + decay & 83.54 & 29.47 & 33.38 & 29.87 & 29.24 & 28.39 & 28.33 & 27.59 \\
        w/o memory & 84.73 & 31.38 & 34.02 & 31.44 & 31.28 & 30.57 & 30.84 & 30.11 \\
        w/o adaptation & 83.86 & 30.84 & 33.10 & 31.23 & 31.03 & 30.09 & 30.21 & 29.38 \\
        w/o mixed DMD & 85.36 & 30.91 & 33.57 & 30.75 & 31.11 & 30.32 & 30.27 & 29.47 \\
        \midrule
        Full model & \textbf{86.44} & \textbf{32.05} & \textbf{34.26} & \textbf{32.15} & \textbf{31.83} & \textbf{31.64} & \textbf{31.45} & \textbf{30.98} \\
        \bottomrule
    \end{tabular*}
    \vspace{-10pt}
\end{table*}

\paragraph{Multi-prompt interactive generation.}
Table~\ref{tab:supp_ablation_interactive} extends all four ablations to the MemFlow benchmark~\cite{ji2025memflow}. The full model achieves the highest complete-video Quality Score, the highest CLIP mean, and the highest CLIP score in every segment. All four ablations reduce both quality and prompt alignment. Identity + decay is the weakest on both aggregate metrics, and its CLIP score drops from 33.38 in the first segment to 27.59 in the last, compared with 34.26 to 30.98 for the full model. The other variants also show larger first-to-last declines than the full model, indicating that the performance gap is not confined to the initial prompt.

\begin{figure*}[p]
    \centering
    \includegraphics[width=\linewidth,height=0.86\textheight,keepaspectratio]{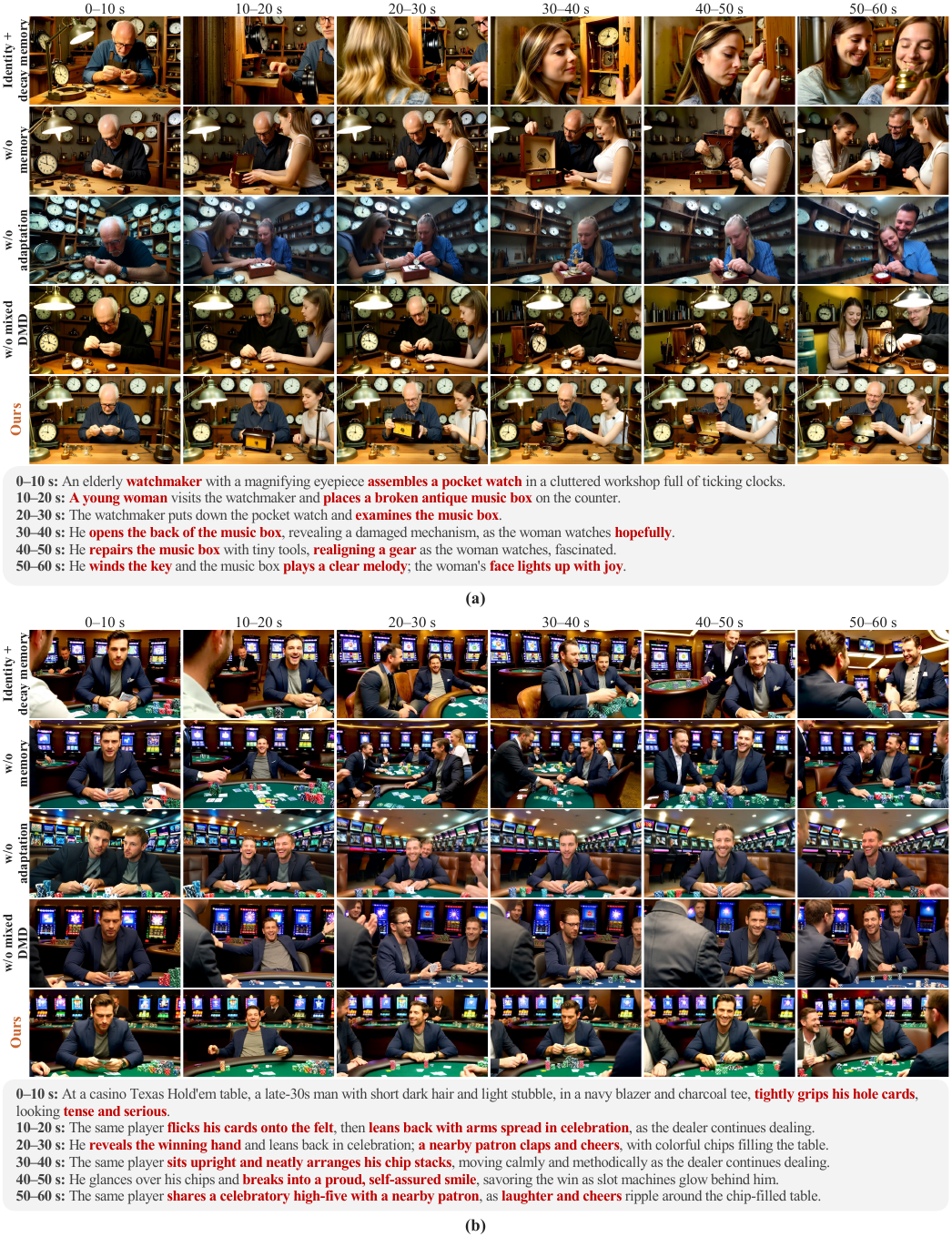}
    \caption{\textbf{Additional qualitative ablations on 60\,s interactive generation.} Each column corresponds to one of six prompt segments; red text highlights the evolving instructions. The watchmaker and card-player examples show different degrees of character drift, scene inconsistency, and missed prompt changes across the four ablations. The full model better preserves the narrative's characters and setting while following the updated prompts.}
    \label{fig:supp_ablation_interactive}
\end{figure*}

Fig.~\ref{fig:supp_ablation_interactive} illustrates the associated consistency and alignment failures. In the watchmaker example, Identity + decay shifts attention away from the watchmaker and the repair task toward close-ups of the visitor. The \emph{w/o memory} variant changes the workshop composition and introduces an additional person in the final segment. The \emph{w/o adaptation} variant changes the visual style and the watchmaker's appearance, and delays or omits the visitor in several segments. The \emph{w/o mixed DMD} variant also fails to consistently include the visitor as instructed, showing that retaining state memory alone does not ensure prompt adherence across the interactive sequence. The card-player example similarly shows changes in character appearance, scene composition, and responses to the requested actions. In contrast, the full model better retains the central characters and setting while responding to new instructions. Together, the two benchmarks support combining a suitable state-memory update with adaptation and mixed long-horizon DMD, rather than relying on any one component alone.

%% file: sec/supp_implementation.tex
\section{Implementation Details}
\label{supp:implementation}

\paragraph{Model.}
We build \method{} on the chunk-wise Causal Forcing model~\cite{zhu2026causal}, a four-step AR generator distilled from Wan2.1-T2V-1.3B~\cite{wan}. It generates videos at $832\times480$ resolution and 16\,FPS, producing three latent frames per chunk with the denoising timesteps $\{1000,750,500,250\}$. Local attention keeps the first chunk (three latent frames) as a sink, together with a nine-latent-frame recent window that includes the current chunk. The state memory is added to all 30 attention layers, and each of the 12 heads maintains a $128\times128$ state. The memory parameters are kept in FP32. Sink chunks are excluded from memory writes, while every completed non-sink chunk is written once through the clean context pass.

\paragraph{Memory adaptation.}
Both adaptation steps (Sec.~3.3 of the main paper) freeze the backbone and optimize only the memory parameters on the Wan2.1-14B-synthesized dataset released with rCM~\cite{zheng2026rcm}. The frozen chunk-wise Causal Forcing model with full-past causal attention serves as the teacher. Each training sample is a 21-latent-frame clip, from which we sample a target chunk and one of the generator's four denoising timesteps. We use AdamW ($\beta_1=0.9$, $\beta_2=0.999$, no weight decay) with a 50-iteration linear warmup followed by cosine decay. The attention-output step runs for 200 iterations, with the learning rate decaying from $10^{-4}$ to $5\times10^{-6}$ and gradient clipping at 0.1. Initialized from this step, the velocity step runs for 500 iterations, with the learning rate decaying from $2\times10^{-6}$ to $2\times10^{-7}$ and gradient clipping at 1.0.

\paragraph{Short-sequence DMD.}
Initialized from the adapted model, short-sequence DMD jointly trains the generator backbone and memory on 21-latent-frame (5\,s) rollouts with VidProM~\cite{wang2024vidprom} prompts. Following Self Forcing~\cite{huang2026self} and LongLive~\cite{yang2025longlive}, we use Wan2.1-T2V-14B as the frozen real-score model with a guidance scale of 3.0 and Wan2.1-T2V-1.3B as the fake-score model. Both the generator and fake-score model are optimized with AdamW ($\beta_1=0$, $\beta_2=0.999$). The backbone and memory output projection use a learning rate of $2\times10^{-6}$, the remaining memory parameters use $10^{-5}$, and the fake-score model uses $4\times10^{-7}$. The generator is updated once every five fake-score updates. Training uses a global batch size of 16 on 8 GPUs, with EMA of decay 0.99 applied to the generator starting at iteration 200. We use the EMA weights at iteration 400.

\paragraph{Mixed long-horizon DMD.}
Starting from the short-sequence EMA weights, we train rank-256 LoRA adapters ($\alpha=256$) on both the generator and fake-score model, together with the memory parameters. The LoRA and memory parameters use a learning rate of $10^{-5}$, except the memory output projection, which uses $2\times10^{-6}$; the fake-score model uses $2\times10^{-6}$. Memory gradients are clipped to a norm of 1.0. All other DMD settings follow short-sequence training. At each episode boundary, we sample a real-video-prefix continuation with probability $6/7$ and otherwise a complete self-generated streaming rollout.

For a real-video-prefix continuation, we causally prefill $N\in\{12,21,42,81,120,159,180\}$ latent frames of a MiraData~\cite{ju2024miradata} video, and then generate $K\in\{0,1,2,4\}$ detached continuation segments of 18 latent frames each. DMD is applied to the final 21-latent-frame window, which contains 18 newly generated latent frames, subject to $N+18(K+1)\le 240$. Within the preceding history, only the memory writes triggered by its last 21 latent frames retain their computation graphs, through which gradients reach the memory parameters; earlier writes and the history latents themselves are detached.

For a self-generated streaming rollout, we follow LongLive's streaming long tuning~\cite{yang2025longlive} with its switch prompts. The generator first produces 21 latent frames and then extends its own rollout by 18 latent frames per iteration, up to 240 latent frames (60\,s). Each rollout contains one prompt switch at a latent frame sampled from $\{21,39,\ldots,201\}$. We train for 2,000 iterations and use the resulting EMA weights for all long-video and interactive experiments.